\documentclass{article}
\usepackage{arxiv}
\usepackage[T1]{fontenc}
\usepackage[utf8]{inputenc}
\usepackage[numbers,sort&compress]{natbib}
\usepackage{microtype,amsmath,amssymb,booktabs,array,longtable,multirow}
\usepackage[table]{xcolor}
\usepackage{graphicx}
\usepackage{float}
\AddToHook{env/table/begin}{\setlength{\belowcaptionskip}{6pt}}
\floatstyle{ruled}
\newfloat{algorithm}{tbp}{loa}
\floatname{algorithm}{Algorithm}
\usepackage{algpseudocode}
\usepackage[unicode,colorlinks=true,allcolors=blue!45!black]{hyperref}
\usepackage{xurl}
\newcommand{\pics}{\textsc{PICS}}

\makeatletter
\newcommand{\figurecaption}{\def\@captype{figure}\caption}
\makeatother
\newcommand{\KL}{D_{\mathrm{KL}}}

\newcommand{\picsBeginFloat}[2]{%
  \edef\picsNextFloat{\noexpand\begin{#1}[#2]}%
  \picsNextFloat
}
\newlength{\picsTableWidth}

\usepackage{adjustbox}

\newcommand{\picsFigureWorkflowPlacement}{!t}
\newcommand{\picsFigureWorkflowWidth}{0.88\linewidth}
\newcommand{\picsFigureRecoveryPlacement}{!htbp}
\newcommand{\picsFigureRecoveryWidth}{0.62\linewidth}
\newcommand{\picsFigureDatasetSizePlacement}{!htbp}
\newcommand{\picsFigureDatasetSizeWidth}{0.86\linewidth}
\newcommand{\picsFigureFailurePlacement}{!htbp}
\newcommand{\picsFigureFailureWidth}{0.82\linewidth}
\newcommand{\picsFigureMemoryPlacement}{!htbp}
\newcommand{\picsFigureMemoryWidth}{0.65\linewidth}

\newcommand{\picsTableHyperparametersPlacement}{!htbp}
\newcommand{\picsTableHyperparametersWidth}{0.86\linewidth}
\newcommand{\picsTableBackbonePlacement}{!htbp}
\newcommand{\picsTableBackboneWidth}{0.90\linewidth}
\newcommand{\picsTableMainPlacement}{!htbp}
\newcommand{\picsTableMainWidth}{0.82\linewidth}
\newcommand{\picsTableRanksPlacement}{!htbp}
\newcommand{\picsTableRanksWidth}{0.82\linewidth}
\newcommand{\picsTableTransferPlacement}{!htbp}
\newcommand{\picsTableTransferWidth}{0.92\linewidth}
\newcommand{\picsTableRuntimePlacement}{!htbp}

\newcommand{\picsResizeTable}[2]{\adjustbox{max width=#1}{#2}}

\newcommand{\picsAlgorithmPlacement}{!htbp}
\newcommand{\picsAlgorithmBodyBegin}{\centering\begin{minipage}{0.87\linewidth}}
\newcommand{\picsAlgorithmBodyEnd}{\end{minipage}}

\renewcommand{\headeright}{A Preprint}
\renewcommand{\shorttitle}{Portable In-Context Sets for Tabular Foundation Models}
\date{}

\title{Portable In-Context Sets for Tabular Foundation Models via Derivative-Free Evolutionary Prototype Generation}

\author{%
  Oroel Ipas\textsuperscript{2}\thanks{Corresponding author: \texttt{oroel@ugr.es}} \quad
  Guillermo Gomez-Trenado\textsuperscript{2} \quad
  Roc\'io Romero-Zaliz\textsuperscript{1,2,3,4} \quad
  Isaac Triguero\textsuperscript{1,2} \\[4pt]
  \small\textsuperscript{1} Department of Computer Science and Artificial Intelligence (DECSAI) \\
  \small\textsuperscript{2} Andalusian Research Institute in Data Science and Computational Intelligence (DaSCI) \\
  \small\textsuperscript{3} Research Center in Information and Communication Technologies (CITIC-UGR) \\
  \small\textsuperscript{4} Instituto de Investigaci\'on Biosanitaria Ibs.GRANADA \\
  \small University of Granada, Granada, 18071, Spain
}

\begin{document}
\maketitle

\begin{abstract}
Tabular foundation models use labeled examples as context, with the computational cost of standard attention growing quadratically with context size. Smaller contexts can reduce inference costs, and at a fixed size, synthetic examples may preserve predictive performance better than selected training instances. Prior work has relied on predictor gradients or model-specific context representations, leaving open whether class probabilities suffice to learn a compact synthetic context in the original feature space. We introduce PICS (Portable In-Context Sets), a derivative-free dataset distillation method that uses differential evolution to optimize the feature values of synthetic examples. PICS scores each candidate by comparing the frozen predictor's class probabilities under that context with the teacher's out-of-fold probabilities for every training instance, with additional supervision from observed labels. PICS builds a single global context in the original feature space that can be reused unchanged across compatible models. At a 1\% context budget, PICS with TabPFN retains an average of 93.3\% of the full-context ROC AUC across all 38 classification datasets in TabArena v0.1. This trend holds across models, with transferred contexts retaining an average of 90.1\% of the target models' full-context AUC over nine source--target pairs. Our runtime analysis shows that reusing a context for batched inference can offset its construction cost relative to sequential query-specific nearest-neighbor retrieval.

Code, configurations, and results are available at \url{https://github.com/oroelipas/PICS}.
\end{abstract}

\newcommand{\sep}{\and}

\section{Introduction}\label{sec:introduction}

General-purpose AI systems (GPAIS) have changed how machine learning is applied by enabling a single pretrained model to solve tasks it was not specifically trained for~\citep{triguero2024general}. Tabular foundation models (TFMs) extend this paradigm to tabular data, which are widely used in healthcare, cybersecurity, finance, natural sciences, and industry~\citep{breugel2024position, deng2026enhancing}. TFMs have  recently emerged as competitive alternatives to established methods on small and medium-sized datasets~\citep{hollmann2025accurate,erickson2025tabarena} and adapt to new prediction tasks through in-context learning, using labeled training examples as context while keeping their pretrained weights fixed~\citep{hollmann2023tabpfn,qu2025tabicl}. In this broader context, evolutionary computation has shown its potential to design and enrich GPAIS, including through the selection and generation of informative data~\citep{molina2025evolutionary}.

In TFMs, the context itself provides a natural target for evolutionary optimization.  When the training set is large, it can include many redundant or uninformative examples that increase memory use and computation at prediction time without necessarily improving predictive performance~\citep{feuer2023sketching,thomas2024localpfn,zabergja2026taco}. Context composition also influences  performance, as equally sized contexts can yield substantially different results~\citep{lucos2026}. The challenge, then, is to reduce context size while preserving the information needed for accurate prediction.

This challenge closely resembles the classical instance reduction problem in data preprocessing~\citep{garcia2015data}: obtaining a reduced set of examples, through instance selection or prototype generation, that preserves the predictive performance achieved with the full training set. Most of that work targets the nearest-neighbor classifier, but instance reduction has also been studied as a general data reduction step across different classifiers~\citep{cano2003using}. Evolutionary algorithms have been widely applied to data preprocessing, from feature selection~\citep{yin2025multi} to instance reduction, where they have historically achieved competitive results by guiding the search with the classifier's own performance~\citep{cano2003using,triguero2011sflsde}.

In the context of TFMs, prior work on context reduction has sought to make prediction feasible when the training set is larger than the contexts seen during pretraining~\citep{chen2026vipcop,thomas2024localpfn}. However, reducing the context can lower memory use and computational cost at prediction time even when the full training set falls within that range. A common strategy is to select training examples, either separately for each query to form a local context~\citep{nagler2023statistical,thomas2024localpfn} or once to form a fixed global context shared across predictions~\citep{feuer2023sketching}. Global context selection can be guided by geometric and class-aware criteria, such as feature-space diversity and class balance~\citep{jadid2026baps}, or by feedback from black-box model evaluations~\citep{chen2026vipcop}.

Alternatively, a compact context can be learned by optimizing the feature values of a small set of labeled synthetic examples to preserve predictive information under a limited row budget. In-context data distillation (ICD) learns such a table in the original feature space by computing gradients through TabPFN while keeping its weights fixed~\citep{ma2024icd}. Because ICD requires gradients, it cannot optimize the synthetic examples when only the predictor’s class probabilities are available. Other approaches, such as TuneTables~\citep{feuer2024tunetables} and TACO~\citep{zabergja2026taco}, learn contexts in internal representations tied to a particular predictor, which limits their direct reuse across models and yields latent contexts that cannot be inspected directly in the original feature space. Evolutionary prototype generation offers an alternative that remains unexplored in these approaches: optimizing synthetic examples in the original feature space using only the class probabilities of a frozen TFM.

We introduce \pics{} (Portable In-Context Sets), a derivative-free approach to global context distillation based on evolutionary prototype generation. Inspired by knowledge distillation~\citep{hinton2015distilling}, \pics{} uses the class probabilities of a pretrained TFM to guide an evolutionary search using Scale Factor Local Search Differential Evolution (SFLSDE), a variant of differential evolution previously shown to be effective for prototype positioning~\citep{triguero2011sflsde}. To obtain out-of-fold teacher probabilities, the TFM predicts each training fold using the remaining folds as context. The search adjusts the synthetic feature values to match these teacher probabilities while accounting for the observed class labels. Reusing the fixed context across queries enables batched prediction and shared context-dependent computations, so its construction cost can be amortized over large workloads. Because the synthetic examples are expressed in the original feature space, the same context can also be supplied unchanged to other compatible TFMs without target-specific optimization. This representation also makes the context inspectable: each prototype consists of feature values that can be examined by a domain expert.

We evaluate \pics{} on all 38 classification datasets in TabArena v0.1, using the TabArena-Lite single-split setting~\citep{erickson2025tabarena}. Using TabPFN as the backbone and a context budget of 1\% of the training set, \pics{} retains 93.3\% of the full-context area under the receiver operating characteristic curve (AUC) on average and improves on class-balanced random selection at the same budget by an average of 6.41 AUC points. In cross-model transfer, the contexts retain 90.1\% of the target models' full-context AUC on average across all tested source--target pairs. Regarding computational efficiency, \pics{} reduces resident GPU memory by up to 92.5\% relative to full-context inference. Under the evaluated batched inference setting, our timing projections place the median break-even point against query-specific k-NN retrieval at approximately 2005 queries.

The contributions of this work are:
\begin{itemize}
    \item We introduce \pics{}, a derivative-free method that uses differential evolution to optimize a compact, fixed set of labeled synthetic examples in the original feature space, using class probabilities from a frozen TFM as feedback.
    \item We benchmark predictive performance across four context budgets, assessing the effectiveness of \pics{} across three TFM backbones and comparing it with class-balanced random selection, gradient-based distillation, and query-specific retrieval.
    \item We quantify cross-model transfer across source--target pairs by supplying the same synthetic examples and labels to compatible TFMs without target-specific optimization.
    \item We measure resident GPU memory relative to full-context inference and estimate when batched reuse of a fixed context offsets its construction cost relative to query-specific retrieval.
\end{itemize}

The rest of the paper is organized as follows. Section~\ref{sec:related} reviews related work on tabular foundation models and context reduction. Section~\ref{sec:method} describes how PICS constructs a compact context through evolutionary prototype generation. Section~\ref{sec:experiments} presents the benchmark and evaluation protocol. Section~\ref{sec:results} discusses predictive performance, cross-model transfer, and computational efficiency. Section~\ref{sec:conclusion} summarizes the findings and outlines directions for future work.

\section{Related work}\label{sec:related}

Tabular foundation models use labeled examples as context, which connects the construction of compact contexts to the classical problem of instance reduction. Section~\ref{sec:tfm-icl} introduces tabular foundation models and in-context learning, and Section~\ref{sec:instance-reduction} reviews instance selection and prototype generation. Section~\ref{sec:context-optimization} examines how existing approaches to context optimization differ in predictor access, context representation, and reuse across queries or models.

\subsection{Tabular foundation models and in-context learning}\label{sec:tfm-icl}

TFMs perform in-context learning by conditioning pretrained predictors on labeled examples from a new task, without updating their weights. This paradigm was established by prior-data fitted networks (PFNs)~\citep{muller2022pfn} and first demonstrated for tabular classification by TabPFN~\citep{hollmann2023tabpfn}. Subsequent models, including TabICL~\citep{qu2025tabicl,qu2026tabiclv2}, TabDPT-Turbo (v1.2)~\citep{hosseinzadeh2026tabdptturbo}, and TabFM~\citep{kong2026tabfm}, and newer generations of TabPFN~\citep{hollmann2025accurate, priorlabs2026tabpfn3}, have extended this paradigm through different architectures and pretraining strategies. Knowledge acquired during pretraining can give TFMs an advantage over conventional baselines trained from scratch when labeled data are scarce~\citep{hollmann2023tabpfn,hollmann2025accurate}. Their ability to make accurate predictions from small contexts makes them well suited to assessing how much predictive performance different data reduction methods preserve.

\subsection{Instance reduction: selection and generation}\label{sec:instance-reduction}

Instance reduction is a classical data preprocessing problem that aims to preserve predictive performance while reducing the number of training examples~\citep{garcia2015data}. A reduced set can be obtained by selecting existing instances or by generating new prototypes. The nearest-neighbor literature provides extensive taxonomies and empirical comparisons of methods for both tasks~\citep{garcia2012prototype,triguero2012pg}. Instance selection has also been studied as a preprocessing step for other classifiers, including C4.5 decision trees~\citep{cano2003using}. For prototype generation, differential evolution offers a way to optimize prototype coordinates by evaluating candidate sets against a scalar objective~\citep{storn1997differential}. In a comparative study of differential evolution methods for prototype positioning, \citet{triguero2011sflsde} reported competitive results for SFLSDE in nearest-neighbor classification.

\subsection{Context optimization for tabular foundation models}\label{sec:context-optimization}

In tabular in-context learning, a reduced set of examples can serve directly as the prediction context. Context optimization therefore concerns both which examples the context contains and how it is used across queries. Prior work on context selection shows that equally sized subsets can yield substantially different predictive performance in TabPFN~\citep{lucos2026}. We review global example selection, learned contexts and compression, and query-dependent context construction as complementary approaches.

\paragraph{Global example selection}

One way to build a shared context for tabular in-context learning is to select examples that represent the structure of the training data. This idea draws on coreset-based active learning, where geometric coverage guides the selection of examples for annotation~\citep{sener2018coreset}. Early work on TabPFN explored this idea by comparing $k$-means summaries with random sampling~\citep{feuer2023sketching}. BAPS broadens the criteria for representativeness by combining class-aware allocation with criteria based on class boundaries, density, and diversity~\citep{jadid2026baps}. The same goal of finding representative examples arises in cold-start selection, where \citet{lucos2026} use a label-free latent space to select examples before annotation. VIP-COP brings the predictor into the selection process, using black-box predictive feedback to guide the selection of examples and features, including from augmented candidate pools~\citep{chen2026vipcop}.

\paragraph{Learned contexts and compression}

Dataset distillation learns a small synthetic dataset to approximate the effect of training on a larger one~\citep{wang2018datasetdistillation}. In the tabular domain, TAME generates synthetic examples by matching class-wise feature distributions across randomly sampled embedding spaces~\citep{barnoviciu2026tame}. ICD adapts this idea to context construction, optimizing synthetic feature-space examples through gradients of a frozen TabPFN~\citep{ma2024icd}. TuneTables learns task-specific soft prompts in the model's embedding space~\citep{feuer2024tunetables}, and TACO jointly trains a compressor and predictor to produce cacheable latent contexts~\citep{zabergja2026taco}. While the soft prompts and latent contexts are model-specific, ICD's labeled table can be supplied to another compatible TFM. The \emph{predictive transferability} of a labeled context is the extent to which it retains predictive utility when the same examples and labels are used with another TFM on the same task. When that utility is retained, the cost of constructing the context can be amortized across models.

\paragraph{Query-dependent context construction}

A complementary strategy adapts the context to the neighborhood of each query. Nearest-neighbor retrieval underlies Nagler's localized PFNs~\citep{nagler2023statistical} and was used in the original TabDPT during pretraining and inference~\citep{ma2025tabdpt}. Related methods refine query-specific context construction through learned retrieval representations (Localized TabICLv2)~\citep{guta2026localized}, task-specific fine-tuning (LoCalPFN)~\citep{thomas2024localpfn}, or adaptive shot selection based on local structure (ARASH)~\citep{jamalidinan2026arash}. This query-specific selection can require a different context for every instance. Group-based methods aim to reduce the number of distinct contexts by sharing support sets across queries: MICP routes queries to contexts defined by training-data clusters~\citep{xu2025mixturepfn}, whereas CRUMB clusters the queries and selects a training context for each group based on distributional similarity~\citep{heredge2026crumb}. These strategies still require a retrieval pool or group-specific supports, whereas a fixed global context can be reused across all queries.

\bigskip
The work reviewed above leaves open whether inference alone can guide the synthesis of a labeled context that retains its predictive utility across TFMs. PICS addresses this question by using probabilities from a frozen model to guide derivative-free prototype generation and by evaluating the resulting context with compatible TFMs.

\section{PICS: Evolutionary prototype generation for context distillation}\label{sec:method}

PICS constructs a compact labeled context by optimizing its predictive effect on a frozen TFM. Figure~\ref{fig:pics-figure-1} shows how PICS turns labeled training data into a single synthetic context that can be reused across queries and compatible TFMs. Section~\ref{sec:context-representation} defines the data partitions, context budgets, and prototype representation. Section~\ref{sec:distillation-objective} explains how teacher probabilities and observed labels are used to score candidate contexts. Section~\ref{sec:evolutionary-search} details the evolutionary search.

\picsBeginFloat{figure}{\picsFigureWorkflowPlacement}
\centering
\includegraphics[width=\picsFigureWorkflowWidth]{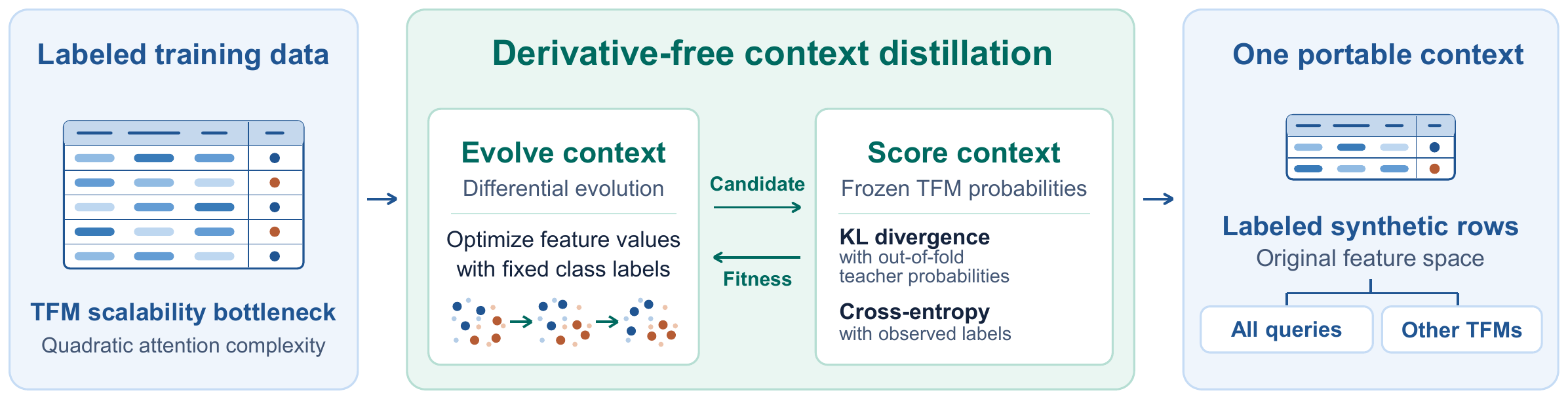}
\caption{Overview of PICS. A frozen TFM produces out-of-fold class probabilities from the training set. Differential evolution adjusts synthetic feature values with fixed class labels, scoring each candidate against the teacher probabilities and observed labels. The resulting context is expressed in the original feature space for reuse at inference.}\label{fig:pics-figure-1}

\end{figure}

\subsection{Partitions, budgets, and representation}\label{sec:context-representation}

For a classification task, PICS uses differential evolution to construct a context from the complete training partition $\mathcal D_{\mathrm{train}}$, with the test partition $\mathcal D_{\mathrm{test}}$ reserved only for final evaluation. Given $N_{\mathrm{train}}=|\mathcal D_{\mathrm{train}}|$ training instances and $C$ classes, a nominal budget of $r$ percent of the training partition yields a context of size

\begin{equation}
 K_r=\max\left(C,\left\lceil \frac{rN_{\mathrm{train}}}{100}\right\rceil\right).\label{eq:budget}
\end{equation}

The resulting number of instances is rounded up to the nearest integer, and a minimum of one instance per class is enforced to ensure that every class is represented.

The context $\mathcal S=\{(v_k,c_k)\}_{k=1}^{K_r}$ consists of $K_r$ synthetic prototypes, each with a feature vector $v_k\in\mathbb R^d$ and a class label $c_k$, where $d$ is the number of features. At initialization, prototype slots are allocated to balance the classes. If a class contains fewer training instances than the number of prototype slots allocated to it, the remaining slots are redistributed among classes with sufficient training instances. Of the 38 benchmark datasets, three required reallocation at the $4\%$ budget and six at the $8\%$ budget. Once assigned, the class labels are held fixed while the prototype coordinates are optimized.

After optimization, we reverse scaling and categorical encoding to recover prototypes in the original feature space. Their features and labels can then be supplied to a compatible TFM using its own preprocessing.

\subsection{Probability-based distillation objective}\label{sec:distillation-objective}

PICS adapts knowledge distillation~\citep{hinton2015distilling} to context construction. The same frozen TFM serves as both teacher and student, and the teacher's class probabilities guide the optimization of the synthetic context.

To obtain the teacher targets (Algorithm~\ref{alg:pics}, lines~\ref*{alg:pics-teacher-start}--\ref*{alg:pics-teacher-end}), we split the training set into five stratified folds and predict each fold using the other four as context. This yields an out-of-fold (OOF) class-probability vector $p_j$ for every training row $j$. These teacher probabilities are computed once before the search and reused for every candidate. For each candidate synthetic context $\mathcal S$, the student predicts those same rows using $\mathcal S$ as context, yielding the corresponding probability vectors $q_j(\mathcal S)$.

We seek a compact context that reproduces the teacher's predictive distributions and assigns high probability to the observed labels. The mean Kullback--Leibler divergence, $D_{\mathrm{KL}}$, from the teacher to the student over all training rows measures how closely the student's predicted class distributions match those of the teacher. A class-balanced cross-entropy term anchors the student predictions to the observed labels and gives each class equal weight within that term. The distillation loss combines the two terms as follows:
\begin{equation}
 L(\mathcal S)=\frac{1}{N_{\mathrm{train}}}\sum_{j=1}^{N_{\mathrm{train}}}\KL(p_j\Vert q_j(\mathcal S))
 +\lambda L_{\mathrm{CE,bal}}(\mathcal S),\quad\lambda=0.1.\label{eq:loss}
\end{equation}
We set $\lambda=0.1$ to assign a larger coefficient to the distillation term while retaining direct supervision from the observed labels. We compute $L_{\mathrm{CE,bal}}$ by averaging the cross-entropy within each class and then averaging over classes:
\begin{equation}
 L_{\mathrm{CE,bal}}(\mathcal S)=-\frac{1}{C}\sum_{c=1}^{C}\frac{1}{N_c}
 \sum_{j:y_j=c}\log q_{j,c}(\mathcal S),\label{eq:ce}
\end{equation}
where $y_j$ is the observed label for row $j$, $N_c$ is the number of training rows in class $c$, and $q_{j,c}(\mathcal S)$ is the student's predicted probability for that class. The search maximizes the fitness $-L(\mathcal S)$.

PICS only requires inference access to a TFM that accepts labeled contexts and returns class probabilities. Equation~\eqref{eq:loss} scores each candidate synthetic context using the student's predicted probabilities, the teacher's out-of-fold probabilities, and the training labels.

\picsBeginFloat{algorithm}{\picsAlgorithmPlacement}
\caption{PICS context construction}\label{alg:pics}
\picsAlgorithmBodyBegin
\small
\begin{algorithmic}[1]
\Require Training partition $\mathcal D_{\mathrm{train}}$, budget percentage $r$, frozen TFM, search limits
\Ensure Optimized labeled context $\mathcal S^\star$
\State Compute five-fold stratified OOF teacher probabilities using the other four folds as context for each fold\label{alg:pics-teacher-start}
\State Assemble the teacher probabilities in training-row order\label{alg:pics-teacher-end}
\State Compute $K_r$ using Eq.~\eqref{eq:budget} and assign shared labels by balanced class allocation\label{alg:pics-initialization-start}
\State Initialize the population from same-class training rows and score each context on all training rows\label{alg:pics-initialization-end}
\For{each generation}\label{alg:pics-search-start}
    \For{each parent in the population}
        \State Adapt search parameters or refine the best individual's scale factor
        \State Generate a trial context by mutation and row-wise crossover
        \State Project the trial and evaluate its fitness $-L$ using the fixed OOF targets
        \If{the trial improves the parent's fitness}
            \State Replace the parent with the trial
        \EndIf
    \EndFor
\EndFor\label{alg:pics-search-end}
\State $\mathcal S^\star \gets$ projected context with the highest fitness in the final population\label{alg:pics-output-start}
\State \Return $\mathcal S^\star$\label{alg:pics-output-end}
\end{algorithmic}
\picsAlgorithmBodyEnd
\end{algorithm}

\subsection{Evolutionary search}\label{sec:evolutionary-search}

We use SFLSDE, introduced by \citet{neri2009scale}, which combines parameter self-adaptation with local search over the mutation scale factor. Its derivative-free search is well suited to our mixed search space of continuous and discrete features because we can project discrete coordinates onto admissible values before scoring each candidate with the distillation loss. We use the Rand-to-Best/1 mutation strategy because it showed the strongest overall performance among the SFLSDE variants across both small and large datasets in the nearest-neighbor prototype generation study by \citet{triguero2011sflsde}.

To initialize the search (Algorithm~\ref{alg:pics}, lines~\ref*{alg:pics-initialization-start}--\ref*{alg:pics-initialization-end}), PICS sets the context size, assigns the shared class labels, and samples a population of 20 individuals. Each individual represents a complete candidate context through a matrix $V_i\in\mathbb R^{K_r\times d}$ with one row per prototype. The class allocation described above defines a single label vector shared by all 20 individuals and held fixed throughout the search. The first individual is initialized by sampling training rows without replacement within each class. For each of the other 19 individuals, a training row of the assigned class is sampled independently for each prototype slot, so the same row can be drawn more than once.

In each generation (Algorithm~\ref{alg:pics}, lines~\ref*{alg:pics-search-start}--\ref*{alg:pics-search-end}), mutation combines differences between population members with a direction toward the current best individual. Crossover replaces entire prototype rows, while self-adaptation and scale-factor local search adjust exploration. Each trial is evaluated using Eq.~\eqref{eq:loss} and retained only if it improves its parent's fitness. Each budget is optimized independently for 150 generations, returning the best projected context (Algorithm~\ref{alg:pics}, lines~\ref*{alg:pics-output-start}--\ref*{alg:pics-output-end}).

Before evaluation and when returning the final context, continuous coordinates are clipped to their normalized training bounds, and categorical and integer coordinates are projected onto valid values. These constraints preserve valid column values but do not enforce dependencies between features, so synthetic rows may contain jointly impossible combinations.

\section{Experimental design}\label{sec:experiments}

The experiments assess whether PICS can reduce context size while preserving predictive performance across models. Sections~\ref{sec:benchmark-preprocessing} and~\ref{sec:predictive-models} describe the benchmark, preprocessing, and predictors. Sections~\ref{sec:comparison-methods} and~\ref{sec:metrics} specify the baselines and their settings, the metrics, and the evaluation protocol. Section~\ref{sec:cross-transfer-protocol} explains how we evaluate contexts across models, and Section~\ref{sec:hardware} reports the hardware used for the runtime and memory measurements.

\subsection{Benchmark and preprocessing}\label{sec:benchmark-preprocessing}

We use all 38 classification datasets in TabArena v0.1~\citep{erickson2025tabarena}, following the single-split setting of TabArena-Lite. We evaluate context budgets of 1\%, 2\%, 4\%, and 8\% of the complete training partition $\mathcal D_{\mathrm{train}}$. For final evaluation, we use the official test partition $\mathcal D_{\mathrm{test}}$ provided by the benchmark. As defined in Eq.~\eqref{eq:budget}, context sizes are rounded up and include at least one instance per class, so the effective percentage may exceed the nominal budget. At the nominal 1\% budget, PICS contexts range from 5 to 1000 rows across datasets, with a median of 43 rows.

For PICS search and student evaluation, we fit the preprocessing on the complete $\mathcal D_{\mathrm{train}}$. SFLSDE evolves prototype coordinates through arithmetic mutations within bounded domains. We therefore apply min--max scaling to put numerical features on a common scale and encode each categorical feature with integer indices rescaled to $[0,1]$. Before scoring a candidate, the algorithm maps floating-point values representing categorical features to nearest valid categorical values. This representation retains one coordinate per feature, keeping the search dimension at $K_r d$, at the cost of imposing an artificial ordering on nominal categories. To generate OOF teacher probabilities, we fit each TFM's internal preprocessing on the four training folds and apply it to the held-out fold.

For the k-NN retrieval baseline, we compute Euclidean distances after min--max scaling the numerical features
and encoding each categorical feature as a single unscaled integer code. We fit these transformations on $\mathcal D_{\mathrm{train}}$.

\subsection{Predictive models}
\label{sec:predictive-models}

We use four pretrained tabular foundation models for in-context classification: TabICL v2~\citep{qu2026tabiclv2}, TabDPT-Turbo v1.2~\citep{hosseinzadeh2026tabdptturbo}, TabPFN-3~\citep{priorlabs2026tabpfn3}, and TabFM 1.0.0~\citep{kong2026tabfm}. We refer to these releases as TabICL, TabDPT, TabPFN, and TabFM throughout the experiments. TabICL, TabDPT, and TabPFN serve as both PICS backbones and evaluation models. Unless stated otherwise, we use TabPFN as the default predictor, motivated by the state-of-the-art performance on TabArena reported in its technical report~\citep{priorlabs2026tabpfn3}. We evaluate TabFM only as a transfer target because of its high inference cost.

Scoring each candidate context requires running the student TFM on the training queries. The cost of repeated fitness evaluations is a well-studied challenge in differential evolution~\citep{ren2025survey}. During the search, we use two student estimators to obtain a cheaper approximation to the distillation loss that an eight-estimator student would yield on the same queries. We use eight estimators both to generate the out-of-fold teacher probabilities before the search and to perform all final test evaluations. This matches the default ensemble size of the three PICS backbones, and we use the same evaluation ensemble size for TabFM.

\subsection{Comparison methods and hyperparameters}
\label{sec:comparison-methods}

At each reduced context budget, we compare PICS with three baselines that cover both instance selection and synthetic context construction.

\begin{itemize}
    \item \textit{Class-balanced random selection}. This baseline provides a reference for using a shared context without optimization. Training instances are sampled without replacement, allocating approximately equal numbers to each class subject to availability, with at least one instance per class. Test AUC is averaged over five selection seeds within each dataset.

    \item \textit{Nearest-neighbor context selection}. This baseline provides a query-specific alternative to a shared context. Following the localization approaches of~\citet{thomas2024localpfn} and~\citet{nagler2023statistical}, it forms a local context for each test query using the features and labels of the $K_r$ nearest instances from $\mathcal D_{\mathrm{train}}$ under Euclidean distance in the preprocessed representation. When the neighborhood contains a single class, that class is assigned probability one. When all retrieved feature vectors are identical but have different labels, the empirical class distribution of the neighborhood is used instead.

    \item \textit{In-context data distillation}. ICD~\citep{ma2024icd} provides a gradient-based baseline for learning a shared synthetic context. We implement it with TabPFN by backpropagating through the frozen predictor to update the synthetic features while keeping their labels fixed. We reserve a stratified 20\% of the complete training partition for validation and fit ICD's preprocessing on the remaining 80\%, which supplies the labeled queries for the cross-entropy objective. We optimize the prototypes with Adam, select the checkpoint with the highest validation AUC (including the initial context as a candidate), and reuse that context for all test queries.
\end{itemize}

We also evaluate the predictor using the entire training partition as context. Table~\ref{tab:comparison-hyperparameters} summarizes the settings for the main comparison, which uses the default predictor specified in Section~\ref{sec:predictive-models}.

\picsBeginFloat{table}{\picsTableHyperparametersPlacement}
\centering
\small
\caption{Hyperparameters for the main comparison methods.}
\label{tab:comparison-hyperparameters}
\renewcommand{\arraystretch}{1.0}
\setlength{\picsTableWidth}{\picsTableHyperparametersWidth}
\begin{tabular}{|>{\raggedright\arraybackslash}p{0.21\picsTableWidth}|>{\raggedright\arraybackslash}p{\dimexpr0.79\picsTableWidth-4\tabcolsep-3\arrayrulewidth\relax}|}
\hline
\textbf{Method} & \textbf{Hyperparameters} \\
\hline
PICS (ours) &
Population size $=20$, generations per budget $=150$, initialization $=$ balanced.
Mutation $=$ Rand-to-Best/1, crossover $=$ row-wise.
Initial scale factors $F$ and crossover rates $CR$ sampled uniformly from $[0,1)$.
Scale-factor search interval $=[0.1,1.0]$; self-adaptation probabilities for $F$ and $CR$ $=0.1$ each.
Local-search thresholds (golden-section search, hill climbing) $=(0.03,0.07)$, with $8$ and $20$ iterations, respectively.
OOF folds $=5$ (stratified), teacher/student estimators $=8/2$.
Balanced cross-entropy weight $\lambda=0.1$ \\
\hline
Random &
Sampling $=$ class-balanced without replacement, test AUC averaged over 5 seeds \\
\hline
$k$-NN retrieval &
Distance $=$ Euclidean, neighbors per query $=K_r$ \\
\hline
ICD &
Optimizer $=$ Adam, learning rate $=0.01$, batch size $=128$, gradient norm cap $=10$.
Max epochs $=200$, patience $=20$ epochs, optimization estimators $=2$.
Validation split $=20\%$ (stratified), selection metric $=$ validation AUC \\
\hline
\end{tabular}
\end{table}

\subsection{Metrics and evaluation protocol}
\label{sec:metrics}

We report positive-class test AUC for binary tasks and macro one-vs-rest test AUC for multiclass tasks. Each calculation uses a fixed predictor, which is the target model in cross-model evaluation. Let $\operatorname{AUC}(m,\ell,r)$ denote the test AUC of method $m$ on dataset $\ell$ at a context budget of $r$ percent. The full-context reference is $\operatorname{AUC}(\text{--},\ell,100)$, where the dash indicates that no method is used since the entire training partition is used directly as context.

The \emph{mean AUC recovery} of method $m$ at budget $r$ is the arithmetic mean, over the $D$ paired datasets, of the percentage of full-context AUC retained on each dataset.

\begin{equation}
\overline{\mathrm{REC}}(m,r)
=\frac{100}{D}\sum_{\ell=1}^{D}
\frac{\operatorname{AUC}(m,\ell,r)}
     {\operatorname{AUC}(\text{--},\ell,100)}.
\label{eq:recovery}
\end{equation}
Overall transfer recovery gives equal weight to the mean recoveries of the nine cross-model pairs.

To compare a constructed context with class-balanced random selection, we report $\overline{\Delta}_{\mathrm{rand}}$ in \emph{AUC points}. For each dataset and context budget, the random reference uses exactly the same number of context rows as method $m$, sampled without replacement with class-balanced selection from the same training partition. Let $\operatorname{AUC}(\mathrm{random},\ell,r)$ be the mean test AUC over five such draws (seeds 0--4). The reported delta is
\begin{equation}
\overline{\Delta}_{\mathrm{rand}}(m,r)
=\frac{100}{D}\sum_{\ell=1}^{D}
\left[\operatorname{AUC}(m,\ell,r)
-\operatorname{AUC}(\mathrm{random},\ell,r)\right].
\label{eq:delta-random}
\end{equation}
Both methods use the same paired datasets, official held-out test split, preprocessing protocol and number of ensemble estimators. A positive delta favors the constructed context, zero indicates equal mean AUC, and a negative delta favors random selection. For example, an AUC increase from 0.75 to 0.80 corresponds to +5 AUC points. For each construction model, the average-transfer delta gives equal weight to the three transfer targets.

\subsection{Cross-model transfer protocol}
\label{sec:cross-transfer-protocol}

The ability to reuse a compact context across different prediction models is one of the central properties investigated in this work. If synthetic instances optimized with one TFM retain their predictive utility when supplied to another, the computational cost of context distillation can be incurred only once, rather than repeated whenever the prediction model changes. PICS makes such reuse possible by representing the distilled context as labeled instances in the original feature space, rather than as model-specific latent representations. However, compatibility at the input level does not necessarily imply predictive transferability, since different TFMs may exploit the same contextual information differently. We therefore evaluate to what extent the predictive performance of a distilled context is preserved when it is transferred to models other than the one used during its construction.

For each classification dataset in the benchmark, we evaluate PICS contexts constructed with TabPFN, TabICL, and TabDPT at budgets of 1\%, 2\%, 4\%, and 8\% of the training set. Each context is tested with its construction model (same-model) and with the other three TFMs (cross-model transfer). Each evaluation uses the same synthetic instances and labels, with no target-specific optimization or selection. Backbone and evaluation settings follow Section~\ref{sec:predictive-models}. As in Section~\ref{sec:metrics}, we report mean test AUC, mean recovery relative to the full training context for the same prediction model and dataset, and the AUC-point difference from five class-balanced random draws of the same size. For each construction model and budget, the cross-model averages give equal weight to the three transfer targets.

\subsection{Computational setup}
\label{sec:hardware}

We collected all runtime measurements for the comparison between PICS and query-specific $k$-NN retrieval (Section~\ref{sec:efficiency}) on NVIDIA Tesla V100-SXM2 GPUs with 32~GB of device memory, timing one dataset at a time on each GPU. We used the same GPU model to measure resident memory for full and distilled contexts.

\section{Results and discussion}\label{sec:results}

The results show how much predictive performance compact synthetic contexts preserve and when reusing them can offset their construction cost. Section~\ref{sec:backbone-selection} compares the TFM backbones used to construct PICS contexts. Section~\ref{sec:main-results} compares PICS with the baselines across context budgets and examines dataset-level failure cases. Sections~\ref{sec:cross-transfer-results} and~\ref{sec:efficiency} report cross-model transfer and computational efficiency, and Section~\ref{sec:discussion} discusses the limitations.

\subsection{Performance across TFM backbones}
\label{sec:backbone-selection}\label{app:same-model-summary}

To assess whether the benefits of context optimization hold across predictors, we evaluate PICS with TabICL, TabDPT, and TabPFN. Table~\ref{tab:avg-same-model} reports mean test AUC, recovery relative to each backbone's full training context, and improvement over its matched class-balanced random selection baseline averaged over five seeds.

Mean AUC and recovery increase with the context budget for all three backbones, while the advantage over class-balanced random selection is largest at the smallest budget. This pattern holds across backbones with different full-context performance. TabPFN achieves the highest mean AUC across all four context budgets, whereas TabDPT achieves the highest relative recovery at the 2\%, 4\%, and 8\% budgets. The comparison with alternative context construction methods uses the default TabPFN configuration described in Section~\ref{sec:predictive-models}.

\picsBeginFloat{table}{\picsTableBackbonePlacement}
\centering
\caption{Evaluation of PICS with three candidate backbones on the same 38 TabArena classification datasets at 1/2/4/8\% training budgets. Each context is evaluated with the same model used to construct it. Each budget reports mean test AUC, mean AUC recovery ($\overline{\mathrm{REC}}$) relative to the corresponding backbone's full training context, and $\overline{\Delta}_{\mathrm{rand}}$ in AUC points versus five class-balanced random draws. All final evaluations and Random controls use eight estimators. The Average row weights the three backbones equally. Bold marks the highest displayed value among the candidate backbones in each column, including ties. The name of the selected backbone is shown in bold.}
\label{tab:avg-same-model}
\small
\setlength{\tabcolsep}{4pt}
\picsResizeTable{\picsTableBackboneWidth}{%
\begin{tabular}{l|rrr|rrr|rrr|rrr}
\toprule
& \multicolumn{3}{c|}{1\%}
& \multicolumn{3}{c|}{2\%}
& \multicolumn{3}{c|}{4\%}
& \multicolumn{3}{c}{8\%} \\
\cmidrule(lr){2-4}\cmidrule(lr){5-7}\cmidrule(lr){8-10}\cmidrule(lr){11-13}
\raisebox{0pt}[0pt][0pt]{\shortstack[l]{PICS\\Backbone}} & $\overline{\mathrm{AUC}}$ & $\overline{\mathrm{REC}}$ & $\overline{\Delta}_{\mathrm{rand}}$
& $\overline{\mathrm{AUC}}$ & $\overline{\mathrm{REC}}$ & $\overline{\Delta}_{\mathrm{rand}}$
& $\overline{\mathrm{AUC}}$ & $\overline{\mathrm{REC}}$ & $\overline{\Delta}_{\mathrm{rand}}$
& $\overline{\mathrm{AUC}}$ & $\overline{\mathrm{REC}}$ & $\overline{\Delta}_{\mathrm{rand}}$ \\
\midrule
TabICL
& 0.800 & 92.3\% & +5.72
& 0.806 & 93.3\% & +3.37
& 0.815 & 94.3\% & +1.35
& 0.829 & 95.9\% & +0.61 \\
TabDPT
& 0.791 & 92.3\% & +5.55 & 0.809 & \textbf{94.4\%} & \textbf{+4.36} & 0.821 & \textbf{95.8\%} & \textbf{+2.24} & 0.829 & \textbf{96.5\%} & \textbf{+0.96}\\
\textbf{TabPFN}
& \textbf{0.806} & \textbf{93.3\%} & \textbf{+6.41}
& \textbf{0.812} & 94.0\% & +3.94
& \textbf{0.824} & 95.5\% & +1.76
& \textbf{0.831} & 96.1\% & +0.66 \\
\midrule
Average
& 0.799 & 92.6\% & +5.89
& 0.809 & 93.9\% & +3.89
& 0.820 & 95.2\% & +1.78
& 0.830 & 96.2\% & +0.74 \\
\bottomrule
\end{tabular}
}
\end{table}

\subsection{Predictive performance across context budgets}
\label{sec:main-results}

We investigate whether optimizing a shared synthetic context without access to model gradients can outperform instance selection and remain competitive with gradient-based distillation and query-specific retrieval. To this end, we compare \pics{} with the methods described in Section~\ref{sec:comparison-methods} across four context budgets.

As shown in Table~\ref{tab:main}, at a 1\% context budget,
\pics{} achieves a mean test AUC of 0.806, retaining 93.3\%
of TabPFN's full-context AUC. At the same budget,
class-balanced random selection achieves a mean test AUC
of 0.742 (85.9\% recovery), resulting in a gain of 6.41
AUC points for \pics{}. Notably, \pics{} achieves nearly
the same mean test AUC at a 1\% budget as random selection
at a 4\% budget (0.806 vs.\ 0.807), using only one quarter
of the context budget.

\picsBeginFloat{table}{\picsTableMainPlacement}\centering\small
\setlength{\tabcolsep}{5pt}
\caption{Mean test AUC ($\overline{\mathrm{AUC}}$) and mean AUC recovery ($\overline{\mathrm{REC}}$) on 38 TabArena classification datasets at 1/2/4/8\% training budgets. Bold marks the best values among global methods ($k$-NN retrieval excluded) within each budget, including ties. AUC recovery uses the full-context TabPFN test AUC of each dataset as the denominator. All methods use TabPFN. The mean of the full-context AUC values is 0.864.}\label{tab:main}
\begin{minipage}{\linewidth}
\centering
\setlength{\tabcolsep}{3pt}
\picsResizeTable{\picsTableMainWidth}{%
\begin{tabular}{@{}ll|rr|rr|rr|rr@{}}\toprule
 & & \multicolumn{2}{c|}{1\%} & \multicolumn{2}{c|}{2\%} & \multicolumn{2}{c|}{4\%} & \multicolumn{2}{c}{8\%}\\
\cmidrule(lr){3-4}\cmidrule(lr){5-6}\cmidrule(lr){7-8}\cmidrule(lr){9-10}
Method & Context & $\overline{\mathrm{AUC}}$ & $\overline{\mathrm{REC}}$ & $\overline{\mathrm{AUC}}$ & $\overline{\mathrm{REC}}$ & $\overline{\mathrm{AUC}}$ & $\overline{\mathrm{REC}}$ & $\overline{\mathrm{AUC}}$ & $\overline{\mathrm{REC}}$\\\midrule
Random & Global & 0.742 & 85.9\% & 0.773 & 89.5\% & 0.807 & 93.4\% & 0.824 & 95.3\%\\
ICD & Global & 0.801 & 92.7\% & \textbf{0.812} & \textbf{94.0\%} & 0.822 & 95.1\% & \textbf{0.834} & \textbf{96.5\%}\\
PICS (ours) & Global & \textbf{0.806} & \textbf{93.3\%} & \textbf{0.812} & \textbf{94.0\%} & \textbf{0.824} & \textbf{95.5\%} & 0.831 & 96.1\%\\
\midrule
$k$-NN retrieval & Query-specific & 0.795 & 91.9\% & 0.815 & 94.3\% & 0.830 & 96.2\% & 0.841 & 97.4\%\\
\bottomrule
\end{tabular}}
\end{minipage}
\end{table}

Mean AUC recovery increases with the context budget for all four methods (Figure 2). As the budget grows from 1\% to 8\%, random selection gains 9.4 percentage points in recovery, compared with 2.8 for \pics{}.

\picsBeginFloat{figure}{\picsFigureRecoveryPlacement}\centering
\includegraphics[width=\picsFigureRecoveryWidth]{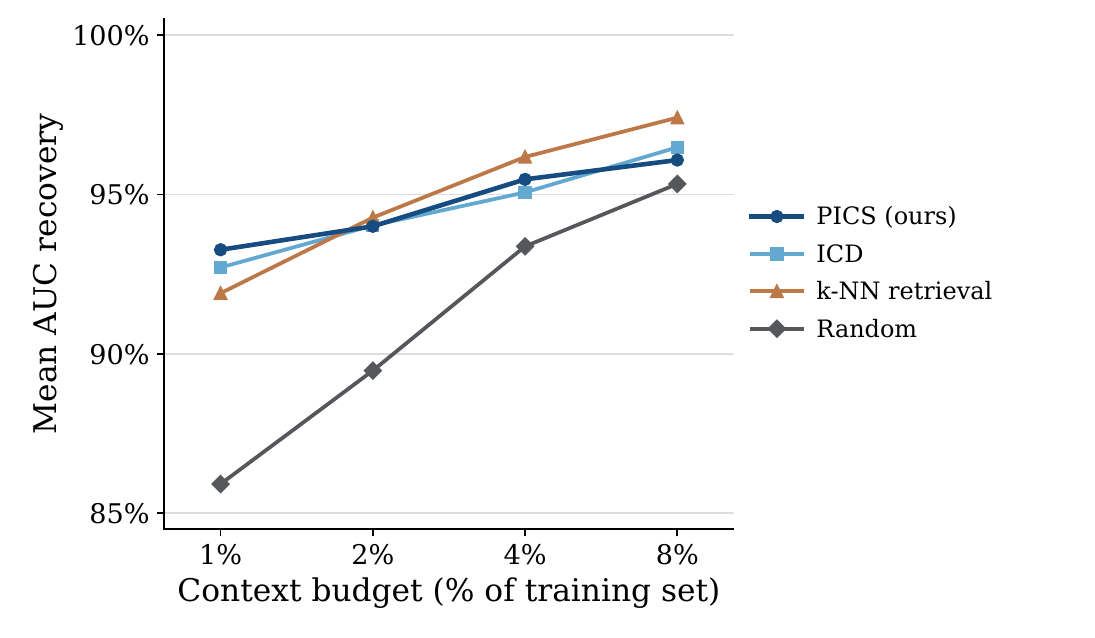}
\caption{Mean AUC recovery ($\overline{\mathrm{REC}}$) across context budgets on 38 TabArena classification datasets. A recovery of 100\% corresponds to the performance of TabPFN using the full training context.}\label{fig:main-auc-recovery}
\end{figure}

To assess whether predictive performance differed across methods, we applied the Friedman test separately at each context budget (Table~\ref{tab:budget-ranks}). Significant differences were found at 1\%, 2\%, and 4\%. At these budgets, two-sided pairwise Wilcoxon signed-rank tests with Holm correction~\citep{demsar2006statistical} showed that \pics{} significantly outperformed class-balanced random selection, while differences with ICD and $k$-NN retrieval were not significant. At 8\%, the mean gain over random selection fell to 0.66 AUC points, and the Friedman test was not significant~($p=0.185$).

\picsBeginFloat{table}{\picsTableRanksPlacement}\centering\small
\setlength{\tabcolsep}{4pt}
\caption{Mean test AUC ranks and $p$-values for TabPFN on the 38 datasets in Table~\ref{tab:main}. We rank methods by dataset and budget (1 is best, ties share the average rank). Bold marks the best mean rank. After a significant Friedman test, we report Holm-adjusted Wilcoxon $p$-values for each baseline versus \pics{} (---). Asterisks mark $p<0.05$ for either~test.}\label{tab:budget-ranks}
\picsResizeTable{\picsTableRanksWidth}{%
\begin{tabular}{@{}l*{4}{rr}@{}}\toprule
 & \multicolumn{2}{c}{1\%} & \multicolumn{2}{c}{2\%} & \multicolumn{2}{c}{4\%} & \multicolumn{2}{c}{8\%}\\
\cmidrule(lr){2-3}\cmidrule(lr){4-5}\cmidrule(lr){6-7}\cmidrule(lr){8-9}
Method & Rank & $p_{\mathrm{Holm}}$ & Rank & $p_{\mathrm{Holm}}$ & Rank & $p_{\mathrm{Holm}}$ & Rank & $p_{\mathrm{Holm}}$\\\midrule
PICS (ours) & \textbf{1.974} & --- & 2.500 & --- & 2.421 & --- & 2.711 & --- \\
ICD & 2.368 & 0.982 & 2.184 & 0.893 & 2.605 & 0.557 & 2.421 & ---\\
$k$-NN retrieval & 2.132 & 0.982 & \textbf{2.132} & 0.893 & \textbf{2.000} & 0.452 & \textbf{2.158} & --- \\
Random & 3.526 & $8.73\times 10^{-6}{}^{*}$ & 3.184 & $0.009^{*}$ & 2.974 & $0.042^{*}$ & 2.711 & --- \\
\midrule
Friedman $p$-value & \multicolumn{2}{c}{$2.16\times10^{-7}{}^{*}$} & \multicolumn{2}{c}{$0.001^{*}$} & \multicolumn{2}{c}{$0.011^{*}$} & \multicolumn{2}{c}{$0.185$}\\
\bottomrule
\end{tabular}}
\end{table}

Figure~\ref{fig:auc-by-dataset-size} shows how the advantage of \pics{}
over random selection varies with training-set size. The same 1\% budget yields
an average of 10 context rows on small datasets and 528 on large ones.
At this budget, \pics{} recovers 92.2\% of full-context AUC on small
datasets, compared with 76.9\% for class-balanced random selection.
On large datasets, random selection outperforms \pics{} at all four
budgets. This pattern suggests that the benefits of context optimization
diminish as absolute context size increases.

\picsBeginFloat{figure}{\picsFigureDatasetSizePlacement}\centering
\includegraphics[width=\picsFigureDatasetSizeWidth]{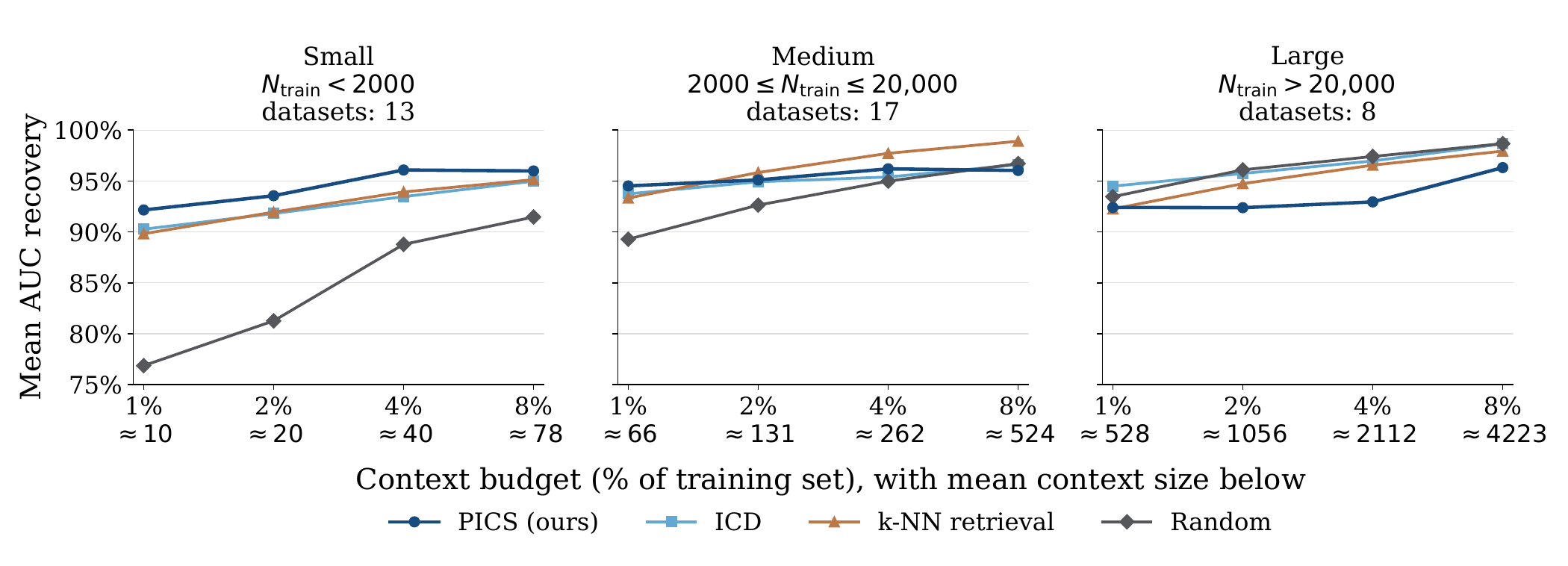}
\caption{Mean AUC recovery ($\overline{\mathrm{REC}}$) across context budgets for 13 small, 17 medium and 8 large TabArena datasets. The numbers below each budget indicate the mean context size in rows for that group.}\label{fig:auc-by-dataset-size}
\end{figure}

\subsubsection{Failure analysis}
\label{sec:failure-analysis}

Although mean test AUC increases with context size,
the recovery curves in Figures~\ref{fig:main-auc-recovery}
and~\ref{fig:auc-by-dataset-size} mask substantial dataset-level variation. Increasing the budget
from 1\% to 8\% reduced the test AUC of \pics{} on 7
of the 38 datasets, while only 10 showed consistent
improvement at every budget step. We next examine where \pics{} underperforms random selection.

At the 4\% budget, PICS achieved test AUCs of 0.566 on \texttt{Diabetes130US} and 0.581 on \texttt{Amazon\_employee\_access}, compared with 0.654 and 0.730 for class-balanced random selection, respectively. At 8\%, the gap narrowed on \texttt{Amazon\_employee\_access} and persisted on \texttt{Diabetes130US}. On both datasets, the single PICS run scored below all five class-balanced random draws at 2\%, 4\%, and 8\% on the same test split. These comparisons show that optimizing the context can yield lower discrimination than sampling the same number of training instances.

Both datasets belong to the large training-set group. To show how they affect the reported averages, Figure~\ref{fig:failure-recovery} repeats the comparison across all datasets and within the large-dataset group after excluding both datasets for all four methods. After this exclusion, PICS achieves substantially higher AUC recovery within the large-dataset group, particularly at intermediate context budgets. This illustrates how a small number of dataset-level failure cases can influence aggregate performance trends.

Larger context budgets may make optimization more difficult, particularly on large datasets, because the search dimension \(K_r d\) increases while the population size and number of generations remain fixed.

\picsBeginFloat{figure}{\picsFigureFailurePlacement}\centering
\includegraphics[width=\picsFigureFailureWidth]{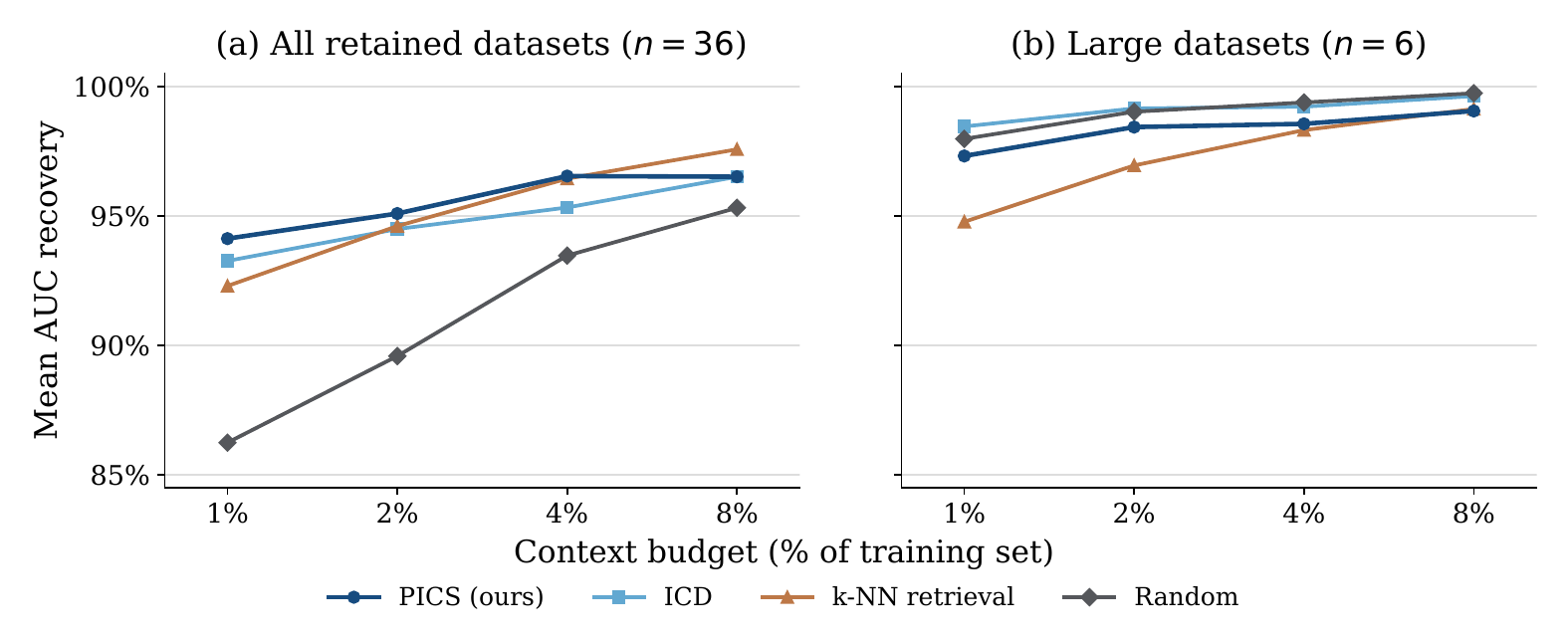}
\caption{Mean AUC recovery ($\overline{\mathrm{REC}}$) by context budget, excluding \texttt{Diabetes130US} and \texttt{Amazon\_employee\_access}. Panel (a) shows all 36 remaining datasets and panel (b) shows the six with more than 20{,}000 training instances.}\label{fig:failure-recovery}
\end{figure}

\subsection{Cross-model transferability}
\label{sec:cross-transfer-results}

Table~\ref{tab:transfer} compares transfer from all three construction models across the same four context budgets. TabFM is included only as a transfer target (Section~\ref{sec:predictive-models}). The contexts retain much of the target models' full-context AUC without target-specific optimization. Mean recovery across the nine cross-model pairs rises from 90.1\% at the 1\% budget to 95.1\% at 8\%, and mean recovery increases at every budget step for all nine cross-model pairs.

Transferred contexts achieve higher mean AUC than class-balanced random selection for all nine source--target pairs at the 1\%, 2\%, and 4\% budgets. The mean advantage falls from 4.23 AUC points at 1\% to 2.38 at 2\% and 0.61 at 4\%. At 8\%, the direction of the difference varies across pairs and the mean difference rounds to zero. This pattern also appears in the shaded same-model references, where the gains over class-balanced random selection are largest at the smallest budget. Context optimization therefore offers the clearest transfer gains when the context budget is tight.

\picsBeginFloat{table}{\picsTableTransferPlacement}\centering\small
\caption{Cross-model evaluation of PICS contexts constructed with TabICL, TabDPT, and TabPFN on the same 38 TabArena classification datasets. Each budget reports mean test AUC, mean AUC recovery ($\overline{\mathrm{REC}}$) relative to the target model\textquotesingle s full training context, and the difference from Random in AUC points ($\overline{\Delta}_{\mathrm{rand}}$, Eq.~\ref{eq:delta-random}). Random uses five class-balanced draws of the same size per dataset and target model. Shaded rows show the same-model results from Table~\ref{tab:avg-same-model}. The transfer average covers the nine cross-model pairs. All evaluations use eight estimators.}\label{tab:transfer}
\setlength{\tabcolsep}{3pt}
\picsResizeTable{\picsTableTransferWidth}{%
\begin{tabular}{ll|rrr|rrr|rrr|rrr}
\toprule
 & & \multicolumn{3}{c|}{1\%} & \multicolumn{3}{c|}{2\%} & \multicolumn{3}{c|}{4\%} & \multicolumn{3}{c}{8\%}\\
\cmidrule(lr){3-5}\cmidrule(lr){6-8}\cmidrule(lr){9-11}\cmidrule(lr){12-14}
\raisebox{0pt}[0pt][0pt]{\shortstack[l]{PICS\\Backbone}} & \raisebox{0pt}[0pt][0pt]{\shortstack[l]{Target\\model}} & $\overline{\mathrm{AUC}}$ & $\overline{\mathrm{REC}}$ & $\overline{\Delta}_{\mathrm{rand}}$ & $\overline{\mathrm{AUC}}$ & $\overline{\mathrm{REC}}$ & $\overline{\Delta}_{\mathrm{rand}}$ & $\overline{\mathrm{AUC}}$ & $\overline{\mathrm{REC}}$ & $\overline{\Delta}_{\mathrm{rand}}$ & $\overline{\mathrm{AUC}}$ & $\overline{\mathrm{REC}}$ & $\overline{\Delta}_{\mathrm{rand}}$\\
\midrule
\rowcolor{gray!12}
TabICL & TabICL & 0.800 & 92.3\% & +5.72 & 0.806 & 93.3\% & +3.37 & 0.815 & 94.3\% & +1.35 & 0.829 & 95.9\% & +0.61\\
 & TabDPT & 0.764 & 89.0\% & +2.88 & 0.789 & 92.0\% & +2.36 & 0.800 & 93.0\% & +0.07 & 0.819 & 95.5\% & +0.01\\
 & TabPFN & 0.786 & 90.8\% & +4.45 & 0.799 & 92.5\% & +2.62 & 0.812 & 94.0\% & +0.56 & 0.825 & 95.4\% & +0.07\\
 & TabFM & 0.765 & 88.1\% & +3.85 & 0.787 & 90.6\% & +1.69 & 0.802 & 92.2\% & +0.04 & 0.819 & 94.3\% & -0.37\\
\midrule
\rowcolor{gray!12}
TabDPT & TabDPT & 0.791 & 92.3\% & +5.55 & 0.809 & 94.4\% & +4.36 & 0.821 & 95.8\% & +2.24 & 0.829 & 96.5\% & +0.96\\
 & TabICL & 0.788 & 91.4\% & +4.52 & 0.791 & 91.7\% & +1.92 & 0.809 & 93.7\% & +0.76 & 0.823 & 95.2\% & 0.00\\
 & TabPFN & 0.789 & 91.5\% & +4.74 & 0.804 & 93.2\% & +3.16 & 0.815 & 94.2\% & +0.80 & 0.828 & 95.8\% & +0.41\\
 & TabFM & 0.777 & 89.7\% & +4.98 & 0.793 & 91.4\% & +2.32 & 0.813 & 93.8\% & +1.07 & 0.823 & 94.8\% & +0.06\\
\midrule
\rowcolor{gray!12}
TabPFN & TabPFN & 0.806 & 93.3\% & +6.41 & 0.812 & 94.0\% & +3.94 & 0.824 & 95.5\% & +1.76 & 0.831 & 96.1\% & +0.66\\
 & TabICL & 0.787 & 91.1\% & +4.49 & 0.798 & 92.5\% & +2.60 & 0.810 & 93.6\% & +0.81 & 0.823 & 95.2\% & -0.01\\
 & TabDPT & 0.770 & 89.8\% & +3.48 & 0.786 & 91.8\% & +2.07 & 0.806 & 93.9\% & +0.66 & 0.817 & 95.2\% & -0.24\\
 & TabFM & 0.773 & 89.2\% & +4.66 & 0.796 & 91.8\% & +2.64 & 0.809 & 93.2\% & +0.68 & 0.823 & 94.8\% & +0.06\\
\midrule
\multicolumn{2}{c|}{\textbf{Transfer average}} & 0.778 & 90.1\% & +4.23 & 0.794 & 91.9\% & +2.38 & 0.808 & 93.5\% & +0.61 & 0.822 & 95.1\% & 0.00\\
\bottomrule
\end{tabular}}
\end{table}

\subsection{Time and memory efficiency}
\label{sec:efficiency}

To evaluate the efficiency of a compact global context generated with \pics{}, we compare our method's total runtime with that of query-specific retrieval to determine when the upfront cost is amortized. We also measure resident GPU memory savings relative to the full training context.

\paragraph{Runtime and amortization}

We compare \pics{} with query-specific $k$-NN retrieval on the same 38 TabArena classification datasets at a 1\% budget, using eight TabPFN estimators (Section~\ref{sec:hardware}). PICS runtime includes five-fold out-of-fold teacher generation, SFLSDE search, final fit, initial key--value (KV) cache construction and inference. We project inference time from warm-cache batches and the first full batch with cache construction. Retrieval times are projected from the mean latency of sampled model-evaluated queries, including neighbor search, preprocessing and prediction, and excluding single-class and constant-feature shortcuts (Section~\ref{sec:comparison-methods}).

Table~\ref{tab:inference_speedup} shows how the projected computational advantage of \pics{} increases with the query workload. At 5000 queries, \pics{} is projected to be faster than $k$-NN retrieval on 32 of the 38 datasets (84\%), and on all 38 at 50{,}000. Over this range, the projected median retrieval runtime increases from 150.8 to 1508.2 minutes, while that of PICS increases from 60.8 to 61.1 minutes. The median break-even workload is approximately 2005 queries, although the workload needed to amortize context construction varies by dataset. At 50{,}000 model-evaluated queries, the median projected speedup over $k$-NN retrieval is $25.0\times$. These gains rely on batched reuse, and may differ from latency gains for individual online queries.

\picsBeginFloat{table}{\picsTableRuntimePlacement}
\centering\small
\caption{Projected runtimes (median [25th, 75th percentiles], minutes) at a 1\% budget on 38 TabArena datasets. PICS totals include context construction, final fit, cache construction and inference in batches of up to 8192 queries. The final column counts datasets where PICS is projected to be faster.}
\label{tab:inference_speedup}
\begin{tabular}{r|rr|c}
\toprule
\# Queries & $k$-NN (minutes) & PICS total (minutes) & PICS faster \\
\midrule
1000 & 30.2 [29.3, 32.4] & 60.8 [32.4, 127.2] & 5/38 \\
5000 & 150.8 [146.3, 161.8] & 60.8 [32.4, 127.2] & 32/38 \\
10{,}000 & 301.6 [292.6, 323.7] & 60.9 [32.4, 127.2] & 34/38 \\
50{,}000 & 1508.2 [1463.0, 1618.4] & 61.1 [32.6, 127.3] & 38/38 \\
\bottomrule
\end{tabular}
\end{table}

\paragraph{GPU memory footprint}

Figure~\ref{fig:full-context-vram} compares resident GPU memory for full-context TabPFN and 1\% PICS contexts. In both settings, we measure the shared model weights and training KV caches of all eight estimators held simultaneously on the GPU after cache construction, excluding temporary memory for cache construction and inference. Relative savings tend to increase with training-set size as the fixed model footprint accounts for a smaller fraction of total memory use. On the largest dataset, \texttt{GiveMeSomeCredit}, resident GPU memory falls from 3.508 to 0.264 GB (92.5\% reduction).

\picsBeginFloat{figure}{\picsFigureMemoryPlacement}
\centering
\includegraphics[width=\picsFigureMemoryWidth]{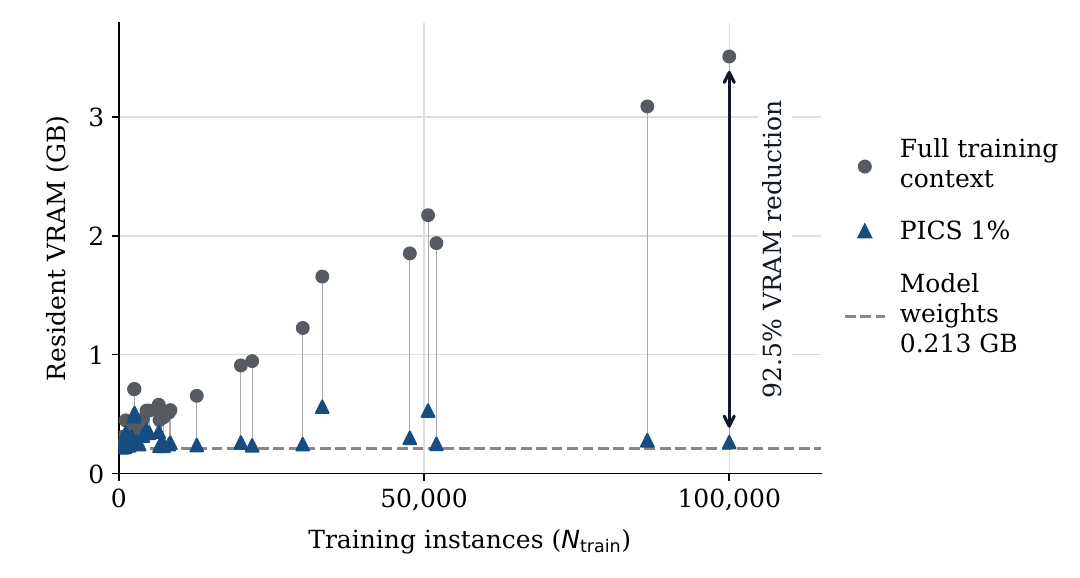}
\caption{Resident GPU memory for full-context TabPFN and 1\% PICS contexts on 38 TabArena datasets. Lines connect paired measurements; the arrow marks the 92.5\% reduction on the largest dataset. The dashed line denotes model weights alone (0.213 GB).}
\label{fig:full-context-vram}
\end{figure}

\subsection{Limitations}
\label{sec:discussion}

The results suggest that evolutionary prototype generation is particularly beneficial under small context budgets. As the budget grows, class-balanced random selection becomes more competitive, reducing the predictive advantage of context optimization. PICS is therefore most beneficial when substantial context compression is required.

Although reusing a fixed context can offset its upfront construction cost in batched inference, the projected break-even point is not the same across datasets, and latency for individual online queries remains unmeasured. We also used a fixed number of generations, leaving open how early the search could stop while preserving predictive performance.

Choosing a context size requires balancing predictive performance against inference cost. Mean test AUC improved with larger contexts, although increasing the budget lowered AUC on some datasets. With a single held-out split and one PICS run per setting, the sensitivity of this pattern to the split and optimizer seed remains uncertain. Percentage-based budgets also translate into different absolute context sizes across datasets, which limits what these comparisons can tell us about choosing a fixed number of rows.

For a given context size, the balanced allocation determines how many prototypes represent each class. Its effect on predictive performance at different levels of training-set imbalance remains open. PICS constrains each feature separately, so a synthetic row can contain values that are valid on their own but incompatible with one another. This limits how literally those prototypes can be interpreted as examples from the domain.

\section{Conclusion and future work}\label{sec:conclusion}

In this work, we introduced PICS, a derivative-free context distillation method that uses the class probabilities of a frozen tabular foundation model to optimize a compact set of labeled synthetic examples. It constructs a single global context that can be reused across queries. Representing the examples in the original feature space allows the same context to be supplied to compatible predictors without target-specific optimization.

Using TabPFN as the backbone, PICS preserved much of the full-context AUC on TabArena and achieved statistically significant gains over class-balanced random selection at small context budgets. In cross-model transfer, the synthetic contexts retained much of the target models' full-context AUC, and their gains over class-balanced random selection followed a similar pattern as the context budget increased. In terms of efficiency, compact contexts reduced resident GPU memory, and our runtime projections indicate that batched reuse can offset the cost of constructing the context relative to query-specific retrieval at sufficiently large workloads.

Future work could explore adaptive stopping to shorten context construction by reducing the number of fitness evaluations. To reduce the cost of each fitness evaluation, it could also build on our cross-model transfer results by pairing a lightweight student with a more capable teacher during context construction. Varying the teacher and student independently would help establish how each choice affects construction cost and predictive performance on the target model.

Future evaluations could also compare fixed row budgets across datasets to guide context-size selection, and repeat each setting across data splits and optimizer seeds to quantify variability. Additional work could examine alternative class allocations under varying imbalance and test whether enforcing feature constraints makes synthetic examples easier to interpret.

\section*{Acknowledgments}

This work is supported by the Knowledge Generation Project PID2023-149128NB-I00, funded by MICIU/AEI/10.13039/501100011033 and by ERDF, EU. R. Romero-Zaliz is also funded by grant DGP\_PIDI\_2024\_00563, co-financed by the Consejería de Universidad, Investigación e Innovación and by the European Union through the ERDF Program for Andalusia 2021–2027. Preliminary experiments were part of the project ``Thematic Center on Mountain Ecosystem \& Remote sensing, Deep learning-AI e-Services University of Granada-Sierra Nevada'' (LifeWatch-2019-10-UGR-01), which has been co-funded by the Ministry of Science and Innovation through the FEDER funds from the Spanish Pluriregional Operational Program 2014-2020 (POPE), LifeWatch-ERIC action line.

\section*{Competing interests}

The authors declare no competing interests.

\section*{Use of generative AI}

The authors used OpenAI's Codex and Anthropic's Claude to help draft, revise and format the manuscript. Codex also assisted with the plotting code and the preparation of an editable draft of the graphical abstract. The authors take full responsibility for the manuscript and all figures, including the graphical abstract.

\bibliographystyle{unsrtnat}
\bibliography{references}
\end{document}